\documentclass[lettersize,journal]{IEEEtran}
\usepackage{amsmath,amsfonts}
\usepackage{algorithmic}
\usepackage{algorithm}
\usepackage{array}
\usepackage[caption=false,font=normalsize,labelfont=sf,textfont=sf]{subfig}
\usepackage{textcomp}
\usepackage{stfloats}
\usepackage{url}
\usepackage{verbatim}
\usepackage{graphicx}
\usepackage{cite}
\usepackage{amssymb}
\usepackage{multirow}
\usepackage{booktabs}
\usepackage{xcolor}
\graphicspath{{figure/}{figures/}}
\begin{document}

\newcommand{\nocolon}[1]{}

\title{DualRepNet: Exploiting Complementary Evidence for Event-Based Tiny Object Detection}

\author{Jaekyeong~Choi, Sunghwan~Yoo, and~Yong~Ju~Jung
\thanks{This work was supported by the National Research Foundation of Korea (NRF) grant funded by the Korean government (MSIT) (IRIS RS-2025-16065170). J. Choi, S. Yoo, and Y. J. Jung are with the School of Computing, Gachon University, Seongnam 13120, South Korea (e-mail: chlworud0722@gachon.ac.kr; dksl1233@gachon.ac.kr; yjung@gachon.ac.kr). \textit{(Corresponding author: Yong Ju Jung.)}}%
}
\markboth{}{}

\maketitle

\begin{abstract}
Event cameras suit tiny unmanned aerial vehicle detection owing to their high temporal resolution, yet identifying the events of targets only a few pixels in size remains difficult.
Such targets leave few appearance cues, and their events appear fragmented and intermittent amid background clutter and sensor noise.
Most existing methods encode prior knowledge of target motion through losses or learned modules, so the basis for deciding which events belong to a target remains implicit in the learned features.
We observe that a passing target tends to produce more events than the usual activity at each location for a short time, and that its events tend to occur together with neighboring events.
Based on these tendencies, we propose DualRepNet, which computes two forms of evidence, temporal distinctiveness and local spatiotemporal coherence, from raw events without learning or motion estimation.
The evidence is kept separate from the features and provided again at every encoder and decoder stage as a condition for feature refinement, and its support relations connect related voxels beyond the convolution kernel.
On EV-UAV, the proposed method improves the intersection over union by 11.3 percentage points and reduces the false alarm rate by 65.8\% compared with PACT, with fewer parameters.
\end{abstract}


\section{Introduction}
\IEEEPARstart{D}{etecting} tiny unmanned aerial vehicles (UAVs) has become increasingly important, because their misuse can threaten public safety and personal privacy~\cite{cuas,antiuav}.
They are often observed at long range, where they occupy only a few pixels and provide few appearance cues~\cite{antiuav410,sodsurvey}.
Frame cameras have been widely used for UAV detection~\cite{antiuav,antiuav410}, but their fixed frame rate and limited dynamic range can cause such targets to be blurred or missed~\cite{gallego}.
Event cameras, in contrast, asynchronously record brightness changes at each pixel with microsecond temporal resolution and a wide dynamic range, which makes them well suited to detecting tiny, fast-moving targets~\cite{gallego,evuav}.
Since each event records where and when a change occurred, the event stream also preserves the timing of activity at each location and its relation to the surrounding activity.

\begin{figure}[!t]
\centering
\includegraphics[width=\columnwidth]{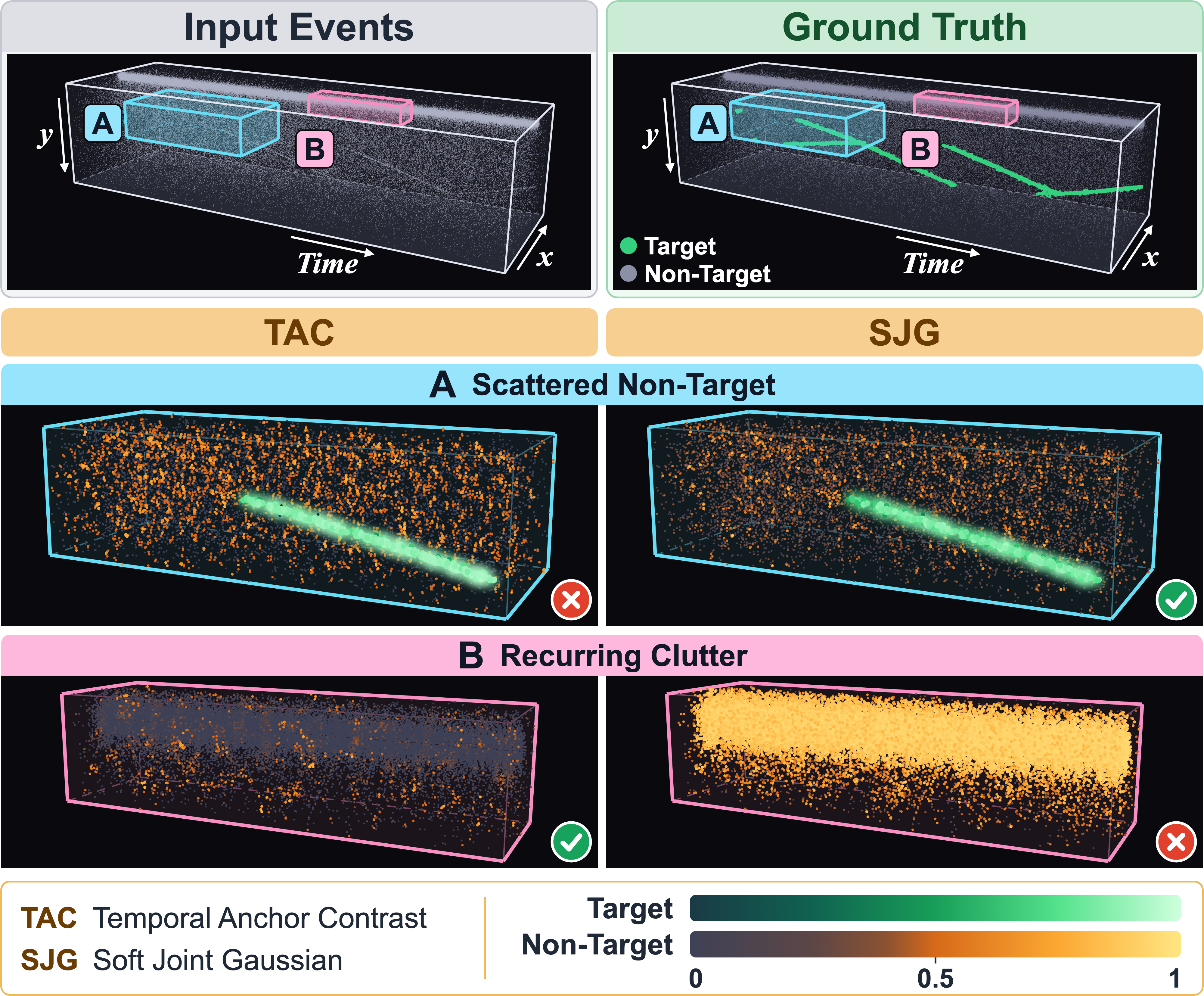}
\caption{Visualization of TAC and SJG on an EV-UAV sequence. Top: input events and ground truth with regions A and B. Bottom: TAC and SJG values in the two regions. Crosses mark where many non-target events are high. Scattered non-target events (A) tend to be high only in TAC, while recurring clutter (B) tends to be high only in SJG. The target in A is high in both.}
\label{fig:motivation}
\end{figure}

Building on these advantages, event-based tiny object detection has recently been addressed as a segmentation problem that treats events as a spatiotemporal point cloud and determines whether each event belongs to a target~\cite{evuav,sptoponet,atrtam,pact}.
However, target events make up only a small fraction of the recorded events, as the targets are extremely small, occupying only about 0.04\% of the image on average in the EV-UAV benchmark~\cite{evuav}.
To address this challenge, several recent studies have mainly used prior knowledge about the trajectory or motion of the target.    
EV-SpSegNet~\cite{evuav} incorporates trajectory continuity into a spatiotemporal correlation loss, while SpTopoNet~\cite{sptoponet} encourages the preservation of trajectory topology through attention and a persistent homology-based loss.
ATR-TAM~\cite{atrtam} reallocates temporal resolution before voxelization according to trajectory linearity and modulates sparse features using directional convolutions.
PACT~\cite{pact} explicitly models short-term motion by estimating voxel-wise velocities and aligning features along them.

Each of these methods focuses on one trajectory or motion cue, but a single cue may not be sufficient to distinguish the target.
This is because an event camera records brightness changes across the entire scene, whether or not they are caused by the target.
In practice, the recorded events include various non-target events caused by background motion, illumination changes, and sensor noise~\cite{gallego,evuav}.
Some of these events can also form continuous or linear trajectories~\cite{atrtam} and thus be confused with the target.

To separate the target from these non-target events, we use two complementary types of evidence with different characteristics instead of relying on a single cue.
In particular, we focus on how to exploit the two types together effectively, so that each can compensate for the limitations of the other.
The evidence consists of Temporal Anchor Contrast (TAC) and Soft Joint Gaussian (SJG), both of which tend to highlight the target but respond to different non-target events.
TAC captures temporal distinctiveness, namely how much the current activity at each location exceeds its usual activity, and can provide a cue for distinguishing brief activity from clutter that recurs at the same location, such as swaying branches or flickering light sources.
SJG captures how strongly each event is supported by recent events at neighboring pixels, and can provide a cue for separating events that occur together from isolated events, such as those caused by sensor noise~\cite{delbruck,guo}.
As shown in Fig.~\ref{fig:motivation}, some scattered non-target events can also be brief and tend to be high only in TAC, while recurring clutter can also span multiple pixels and tends to be high only in SJG.
In contrast, many target events are high in both, so the two types of evidence complement each other in separating the target from different types of non-target events.

Motivated by this complementarity, we consider two main requirements for effectively using TAC and SJG together.
The first is to learn how to combine them for feature refinement, by comparing each location with the rest of the scene.
A fixed rule such as adding or multiplying the two may not suit every scene, because the same TAC or SJG value can stand out in one scene but be common in another.
The second is to use them to gather information from events that are likely to belong to the same target.
Using them only at each location may still not be sufficient, because target events are often fragmented and intermittent~\cite{pact} and some of them can have low TAC or SJG values.
Such events may be distinguished more easily with information from other events of the same target.
However, the sparse convolution commonly used for event point clouds gathers information only from active voxels within the kernel~\cite{graham}, regardless of whether they belong to the target.
SJG can instead identify the past events that strongly support each event, and TAC can filter out recurring clutter among them, so that each target event gathers information mainly from other target events.

Based on these two requirements, we propose DualRepNet, which uses TAC and SJG together to refine voxel features and to link related events.
Each stage of the encoder--decoder network contains an Evidence Block, which compares each voxel feature with a scene-level reference and learns how to refine the feature according to both TAC and SJG.
As the encoder merges several voxels into one, paired evidence pooling takes the TAC and SJG values from the same voxel, because taking them from different voxels could make the merged voxel appear high in both like a target.
Before the final decoder stage, Evidence-Linked Convolution (ELC) links each voxel to the voxels whose past events support it most strongly in SJG, and gathers information from them according to TAC and feature similarity.

The main contributions of this work are summarized as follows.
\begin{itemize}
  \item We introduce two complementary types of evidence, TAC and SJG, to distinguish target events from both scattered non-target events and recurring clutter.
  \item We propose the Evidence Block, which learns to refine the features according to the two types of evidence and a scene-level reference. Paired evidence pooling keeps the TAC and SJG values of the same voxel together across resolutions.
  \item We propose ELC, which uses the support relations obtained while computing SJG to link related voxels and gathers information from them according to TAC and feature similarity, without learning which voxels to connect.
  \item On EV-UAV, DualRepNet improves the intersection over union (IoU) by 11.3 percentage points and reduces the false alarm rate by 65.8\% compared with PACT~\cite{pact}, the strongest compared method, with fewer parameters. Ablation studies show that providing the evidence through the Evidence Blocks improves the IoU by 12.7 percentage points over the same backbone without evidence, and that ELC adds 5.5 percentage points to the network with the Evidence Blocks.
\end{itemize}

The remainder of this paper is organized as follows.
Section~\ref{sec:related} reviews related work, Section~\ref{sec:method} describes the proposed method, Section~\ref{sec:exp} presents the experiments, and Section~\ref{sec:conclusion} concludes this paper.

\section{Related Work}
\label{sec:related}

\subsection{Event Representation and Sparse Processing}
The asynchronous and sparse nature of event streams has motivated extensive research on event representations suitable for neural networks~\cite{gallego}.
Representative approaches include event frames obtained by temporal accumulation, time surfaces encoding the recency of local events~\cite{hots}, and tensor representations constructed using learnable kernels~\cite{gehrig19}. Recurrent architectures have also been employed to process temporally discretized event representations~\cite{rvt}.
To exploit the inherent sparsity of event streams, other approaches adopt graph-based processing~\cite{aegnn}, spiking neural networks~\cite{spikeyolo}, or sparse convolutions that operate only at active locations~\cite{graham}.
Further efforts to improve computational efficiency include asynchronous sparse operations~\cite{messikommer} and selective processing of informative tokens~\cite{smamba}.

These approaches provide effective mechanisms for encoding asynchronous events and reducing computational overhead.
However, the basis for distinguishing targets from the background remains implicit in the encoded features, and the few events of a tiny target are aggregated with the surrounding background as the resolution is reduced.

\subsection{Event-Based Tiny Object Detection and Segmentation}
The limited spatial extent and sparse responses of tiny targets make their detection particularly challenging when events are aggregated into coarse spatiotemporal representations.
On the EV-UAV benchmark~\cite{evuav}, general-purpose event-based detectors~\cite{rvt,spikeyolo} exhibit lower segmentation performance than point-based segmentation methods.
Accordingly, recent studies mainly treat events as a spatiotemporal point cloud or sparse voxels and directly segment the events belonging to targets.
EV-SpSegNet~\cite{evuav} performs event-level segmentation with a sparse convolution-based encoder--decoder and introduces a spatiotemporal correlation loss based on the observation that targets form continuous curves in space-time.
SpTopoNet~\cite{sptoponet} learns local connectivity in the encoder with graph attention modulated by spatial distance among $k$-nearest neighbors, reinforces long-range consistency with a global average feature, and is trained with a persistent homology-based loss so that the topological structure of the prediction matches that of the ground truth (GT).
ATR-TAM~\cite{atrtam} adapts the temporal allocation of sparse voxels according to trajectory linearity and modulates intermediate features using directional spatiotemporal responses.
PACT~\cite{pact} predicts voxel-wise velocities in the encoder and reuses them in the decoder to align features over time, and these velocities are supervised by pseudo targets constructed from the GT labels.
Concurrent approaches exploit event polarity, local activity statistics, and neighborhood geometry.
PointEvent~\cite{pointevent} serializes events and accumulates motion evidence in polarity-specific states of a state-space model.
EviLift~\cite{evilift} normalizes features with scene-level statistics, incorporates local active voxel counts into early encoder features, and preserves fine-scale information across resolutions.
Tabia~\cite{dronelines} derives geometric descriptors from local event neighborhoods without training and provides them as additional input channels.
Separately, motion compensation methods that align events with a motion model and separate misaligned events to detect moving objects have also been studied~\cite{cmax,mitrokhin,stoffregen}.

These methods exploit various cues, including trajectory continuity, topological structure, motion consistency, and local event statistics, through learning objectives, learned modules, or input representations.
However, such cues are typically incorporated into the learned features or introduced at specific stages of the network, rather than maintained as a separate representation that every stage can refer to.
In contrast, DualRepNet computes two complementary types of evidence without GT labels or motion estimation, pools them to match each resolution, and explicitly provides them as conditioning information at every encoder and decoder stage.
At full resolution, the support relations identified by SJG determine which voxels exchange information beyond the convolution kernel, while TAC contributes to the aggregation weights of the linked voxels.
Learned feature similarity further regulates the contribution of the aggregated features.

\subsection{Event Statistics and Background Modeling}
Event cameras generate background activity noise in addition to events triggered by scene brightness changes.
Classical event denoising methods exploit local spatiotemporal correlations to identify isolated events that are likely to be noise~\cite{delbruck,khodamoradi,guo}.
Although neighborhood support is useful for suppressing isolated noise, structured background activity can also exhibit strong spatiotemporal coherence.
In the image domain, background subtraction handles such background activity by modeling each pixel with temporal statistics and detecting deviations from the model as foreground~\cite{stauffer}.

When such statistics are used to discard events during preprocessing, incorrectly rejected target events cannot be recovered by subsequent network layers.
This limitation is particularly relevant to tiny targets that generate few events.
Moreover, isolated sensor noise and recurring background activity exhibit different spatiotemporal characteristics and may require complementary cues for discrimination.
DualRepNet uses these statistics as continuous conditioning information without discarding input events based on their evidence values.
SJG quantifies local spatiotemporal support, while TAC measures the excess of current activity relative to a temporal reference at the same location.

\subsection{Infrared Small Target Detection}
In infrared small target detection, local contrast methods~\cite{lcm,alcnet} emphasize targets by exploiting their intensity differences from surrounding regions, and ALCNet~\cite{alcnet} incorporates local contrast operations into learned feature representations.
Low-rank decomposition methods~\cite{rpcanet,lrrnet} regard the background as a low-rank component and the target as a sparse component and separate the two, and LRRNet~\cite{lrrnet} recovers the low-rank background in feature space and subtracts it to emphasize targets.

TAC shares the motivation of contrast-based detection, but it compares the current activity with the activity at other times at the same location rather than with the spatial surroundings.
Representation-Conditioned Refinement (RCR) also relates each voxel feature to an evidence-weighted scene-level reference, but unlike methods that subtract an estimated background~\cite{lrrnet}, it keeps the original voxel feature and uses its deviation from the reference as an additional condition for refinement.

\subsection{Conditional Feature Modulation}
Conditional feature modulation has been widely studied as a mechanism for adapting intermediate representations to contextual information.
FiLM~\cite{film} performs feature-wise affine transformations conditioned on auxiliary information, while SFT~\cite{sft} and SPADE~\cite{spade} exploit spatially varying semantic information to modulate intermediate features.
SE~\cite{senet} recalibrates channel responses using global statistics of the learned features.
In event-based UAV segmentation, ATR-TAM~\cite{atrtam} employs directional spatiotemporal features to generate modulation masks.

The source of conditioning information varies across these methods, ranging from auxiliary inputs and semantic priors to the learned features themselves.
DualRepNet follows the same principle of conditional modulation, but its conditioning information is the evidence computed from raw events, and this computation involves no learnable parameters.
Based on this evidence, the refinement gate in RCR modulates the feature correction, and the representation gate controls how the refined feature is integrated.

\begin{figure*}[!t]
\centering
\includegraphics[width=\textwidth]{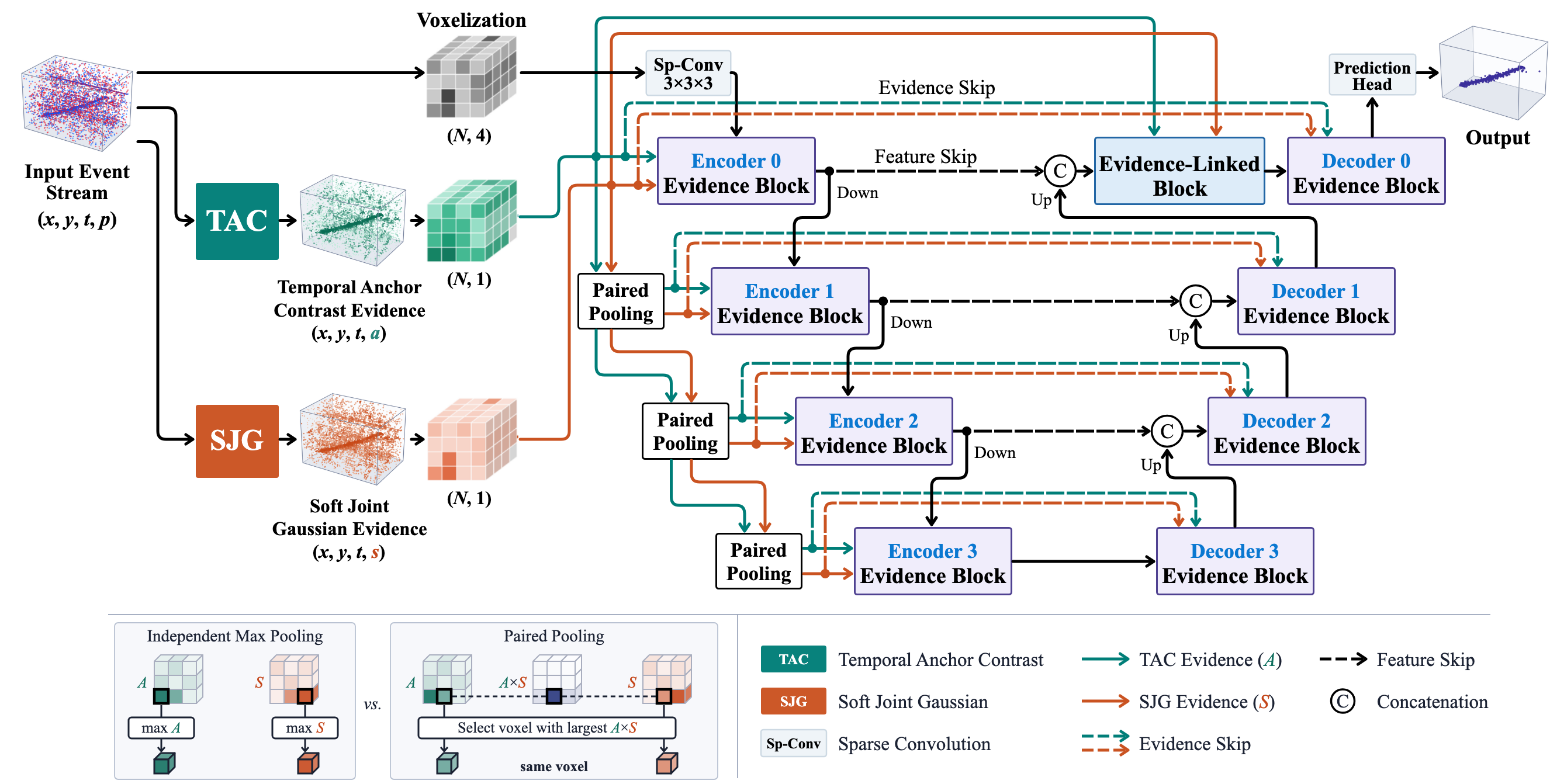}
\caption{Overall architecture of DualRepNet. The two types of evidence, Temporal Anchor Contrast (TAC, $a$) and Soft Joint Gaussian (SJG, $s$), are computed from raw events, voxelized into $A$ and $S$, and maintained as a stream separate from the features. In the encoder, they are passed to the Evidence Block of each stage through paired evidence pooling, and each decoder stage reuses the evidence of the encoder stage at the same resolution (evidence skip connection). The Evidence-Linked Block before the full-resolution decoder stage uses SJG evidence to link each voxel to its donors and TAC evidence to gate the gathered features. The bottom left compares independent max pooling with our paired evidence pooling, which takes both $A$ and $S$ from the voxel with the largest $A \times S$. Each small cube represents a voxel, and darker colors indicate higher values.}
\label{fig:overall}
\end{figure*}

\section{Proposed Method}
\label{sec:method}

\subsection{Overview}
As shown in Fig.~\ref{fig:overall}, DualRepNet builds on an encoder--decoder backbone with sparse convolution~\cite{graham} and uses two complementary evidence representations computed from raw events (Section~\ref{sec:evidence}).
One is Temporal Anchor Contrast (TAC, $a$), which measures how much the current activity at a location exceeds its usual activity.
The other is Soft Joint Gaussian (SJG, $s$), which measures how strongly an event is jointly supported by recent events at several neighboring pixels.
The input event stream and these two types of evidence are then converted into sparse voxels on a $1\,\mathrm{px}\times1\,\mathrm{px}\times1\,\mathrm{ms}$ grid, and only the input event voxels are embedded by a $3\times3\times3$ sparse convolution.
The resulting voxel feature $F_{\mathrm{enc}}^{0}$ passes through four encoder stages and four decoder stages, where skip connections concatenate encoder features with the upsampled decoder features.
Let $l$ denote the stage index, where the encoder and decoder stages with the same $l$ have the same resolution and $l=0$ is the full resolution.

Throughout these stages, both types of evidence are maintained separately from the voxel features and used in two ways.
First, the Evidence Block (EB, Section~\ref{sec:eb}) uses TAC and SJG to refine each voxel feature relative to a scene-level reference and to control how strongly the refined feature contributes to the output of every encoder and decoder stage.
Paired evidence pooling $\mathcal{P}$ transfers the two types of evidence jointly to the next lower resolution as $(A^{l}, S^{l}) = \mathcal{P}(A^{l-1}, S^{l-1})$, where $(A^{0}, S^{0})$ is the voxel evidence obtained by averaging the event-level evidence $(a, s)$ within each voxel.
Each decoder stage reuses the evidence of the encoder stage at the same resolution, which we call the evidence skip connection.
Second, the Evidence-Linked Block (ELB, Section~\ref{sec:elc}) uses SJG to link voxels beyond the convolution kernel and gathers information from the linked voxels according to TAC and feature similarity.
This block is composed of Evidence-Linked Convolution (ELC) and is placed immediately before the full-resolution decoder stage.
The decoder inputs and the stage outputs are summarized as follows.
\begin{equation}
\begin{aligned}
F_{\mathrm{dec}}^{l} &=
\begin{cases}
\mathrm{ELB}(F_{\mathrm{up}}^{l}, A^{l}), \\
F_{\mathrm{up}}^{l}, \\
\hat{F}_{\mathrm{enc}}^{l},
\end{cases}
&& \renewcommand{\arraystretch}{1.2}
\begin{array}{@{}l@{}}
\text{\small$l = 0,$} \\
\text{\small$l \in \{1,2\},$} \\
\text{\small$l = 3,$}
\end{array} \\
\hat{F}_{m}^{l} &= \mathrm{EB}(F_{m}^{l}, A^{l}, S^{l}), &&
\text{\small$\begin{array}{@{}l@{}}
l \in \{0,1,2,3\}, \\
m \in \{\mathrm{enc},\mathrm{dec}\}.
\end{array}$}
\end{aligned}
\label{eq:overview}
\end{equation}
Here, $F_{\mathrm{up}}^{l} = [\hat{F}_{\mathrm{enc}}^{l}, \mathrm{Up}(\hat{F}_{\mathrm{dec}}^{l+1})]$ concatenates the encoder output with the upsampled output of the previous decoder stage.
The links obtained from SJG are also provided to ELB but are omitted from Eq.~\eqref{eq:overview} for simplicity.
The features $F_{m}^{l}$ and $\hat{F}_{m}^{l}$ are the input and output of each stage.
A prediction head is then applied to $\hat{F}_{\mathrm{dec}}^{0}$ and outputs the probability that each voxel belongs to a target.
The event-level prediction is obtained by assigning this probability to the events in each voxel.

\subsection{Complementary Evidence Representations}
\label{sec:evidence}

Deciding whether an event belongs to a target requires a basis that separates target events from noise and background activity.
A tiny target generates only a few events, so the features learned from them provide only a weak basis.
We therefore supply the network with explicit evidence in addition to the learned features.
Such evidence can be obtained from raw events, because target events tend to appear only briefly at each location and together with neighboring events.
TAC ($a$) measures the first property as temporal distinctiveness, and SJG ($s$) measures the second as local spatiotemporal coherence.
The two properties respond to different types of non-target events.
Scattered noise events in otherwise quiet regions may appear temporally distinctive even with only a few events nearby, but tend to have low coherence because they receive limited support from their surroundings.
In contrast, recurring background activity, such as flickering light sources, may exhibit high coherence but tends to have low temporal distinctiveness because it repeatedly occurs at the same location.
Fig.~\ref{fig:motivation} shows an example of both cases.
Since neither property alone is sufficient to identify a target, we use $a$ and $s$ together as complementary evidence representations, and the network learns how to integrate them.
Both are continuous values computed directly from the locations and times of raw events without GT or learnable parameters, and they serve as conditioning information for feature processing rather than as learned features.

\subsubsection{Temporal Anchor Contrast (TAC, $a$)}
TAC ($a$) estimates the temporal distinctiveness of event $i$ by comparing the current activity at its location with the usual activity there.
A high event count alone does not indicate a target, since recurring background activity, such as flickering light sources, can produce just as many events.
However, such background is also active at other times, whereas a target stays at a location only briefly.
TAC therefore uses time windows at other times at the same location as anchors and contrasts the current activity with them.

Let $\mathbf{x}_i$ and $t_i$ denote the location and time of event $i$.
$\mathcal{N}(i)$ is a disk of radius $r_A$ pixels centered at $\mathbf{x}_i$.
The local activity $n_i$ around the current time and the activity $h_i(o)$ in the anchor window shifted in time by an offset $o$ are counted as in Eqs.~\eqref{eq:tac_n} and~\eqref{eq:tac_h}, respectively.
\begin{align}
n_i &= \bigl|\{\, j : \mathbf{x}_j \in \mathcal{N}(i),\ |t_j - t_i| \le \delta \,\}\bigr| - 1, \label{eq:tac_n}\\
h_i(o) &= \bigl|\{\, j : \mathbf{x}_j \in \mathcal{N}(i),\ |t_j - (t_i + o)| \le \delta \,\}\bigr|. \label{eq:tac_h}
\end{align}
The 1 subtracted in Eq.~\eqref{eq:tac_n} accounts for the event itself.
The anchor offset $o$ is chosen from $\mathcal{O} = \{\pm 2\delta, \pm 3\delta, \dots, \pm M\delta\}$, where the smallest offset is $2\delta$ so that the anchor windows do not overlap the current window.
Only offsets whose entire anchor window lies within the observed interval of the sequence are used, and the set of such offsets is denoted by $\mathcal{O}_i$.
The count in the current window is not corrected when the window is truncated by the start or end of the sequence.
The temporal reference activity $m_i$ is the median of $h_i(o)$ over these anchors, and the TAC value $a_i$ is defined as in Eq.~\eqref{eq:tac}.
\begin{equation}
m_i = \operatorname*{median}_{o \in \mathcal{O}_i} h_i(o), \qquad
a_i = \frac{\max(0,\, n_i - m_i)}{n_i + 1}.
\label{eq:tac}
\end{equation}
If $\mathcal{O}_i$ is empty, $a_i$ is set to zero.
The median gives a robust estimate of the usual activity, because transient activity has little effect on it unless it covers about half of the anchor windows or more.
In regions that are continuously active at the same location, such as background structures, $m_i$ tends to be comparable to $n_i$, which makes $a_i$ small.
Conversely, when a target passes and the activity at that location suddenly becomes higher than usual, $a_i$ becomes large.
Normalizing the positive difference by $n_i + 1$ keeps $a_i$ in $[0,1)$ and avoids division by zero.
Since $\mathcal{O}$ includes both past and future offsets, the current formulation is designed for offline event-level segmentation that takes input on a per-sequence basis.
The radius $r_A$ should be large enough to cover the few pixels of a tiny target but small enough to exclude the surrounding background, and the window should be long enough to collect events but much shorter than the range covered by the anchors.

\subsubsection{Soft Joint Gaussian (SJG, $s$)}
SJG ($s$) estimates the local spatiotemporal coherence of event $i$ based on whether events occurred together at several surrounding pixels in the recent past.
A moving target spans several pixels, so its events tend to follow recent events at neighboring pixels.
A single nearby event is not reliable support, however, since noise events can also be adjacent by chance.
SJG therefore weights recent events at surrounding pixels with a spatiotemporal Gaussian and measures how strongly several pixels jointly support the event.
It neither explicitly partitions clusters nor estimates the moving direction and speed of events.

For each neighboring pixel $p$ (excluding the center pixel), we compute the Gaussian affinity with the most recent past event $j$ at $p$ as in Eq.~\eqref{eq:sjg_k}.
\begin{equation}
k_{ij} = \exp\!\left(-\frac{\|\mathbf{x}_i-\mathbf{x}_j\|^2}{2\sigma_s^2} - \frac{(t_i-t_j)^2}{2\sigma_t^2}\right).
\label{eq:sjg_k}
\end{equation}
Here, $\sigma_s$ and $\sigma_t$ are the spatial and temporal bandwidths.
The search is limited to $\|\mathbf{x}_i-\mathbf{x}_j\| \le 3\sigma_s$ and $0 < t_i - t_j \le 3\sigma_t$, because the affinity is close to zero beyond this range.
This affinity is the score $u_i(p)$ of pixel $p$, and $u_i(p) = 0$ if there is no such event.
The direct support $J_i$ is the sum of the scores of the $K$ highest-scoring pixels divided by $K$ as in Eq.~\eqref{eq:sjg_j}.
\begin{equation}
J_i = \frac{1}{K} \sum_{p \in \mathrm{top}\text{-}K} u_i(p).
\label{eq:sjg_j}
\end{equation}
The denominator is fixed to $K$ regardless of the number of active neighboring pixels, so a single pixel can contribute at most $1/K$, and only events jointly supported by several different pixels obtain a large value.
The center pixel is excluded to reduce the influence of repeated events at a single hot pixel.

In sparse target intervals, few pixels around an event are active at the same time, so the direct support may be weak.
To compensate for this, the support is propagated one step from nearby past events that have already received direct support.
Each of these events $q$ passes on its direct support $J_q$ weighted by $k'_{iq}$, so that closer and more recent events pass on more support.
The weight $k'_{iq}$ has the same form and spatial bandwidth as Eq.~\eqref{eq:sjg_k} but uses a shorter temporal bandwidth $\sigma'_t$.
Let $\mathcal{Q}(i)$ be the set of events with $J_q > 0$ that satisfy $\|\mathbf{x}_i-\mathbf{x}_q\| \le 3\sigma_s$ and $0 < t_i - t_q \le 3\sigma'_t$, including those at the center pixel.
The largest value of $J_q\, k'_{iq}$ over $\mathcal{Q}(i)$ is taken as the propagated support $P_i$, and the final score $s_i$ is the larger of $J_i$ and $P_i$ as in Eq.~\eqref{eq:sjg}.
\begin{equation}
P_i = \max_{q \in \mathcal{Q}(i)} J_q\, k'_{iq}, \qquad
s_i = \max(J_i, P_i).
\label{eq:sjg}
\end{equation}
If $\mathcal{Q}(i)$ is empty, $P_i$ is set to zero.
Since $k'_{iq} < 1$, the propagated support is always weaker than the direct support of its source.
The event that provides the strongest propagated support is recorded as the donor of $i$ as in Eq.~\eqref{eq:donor}.
\begin{equation}
d(i) = \operatorname*{arg\,max}_{q \in \mathcal{Q}(i)} J_q\, k'_{iq}.
\label{eq:donor}
\end{equation}
The donor is recorded whenever $\mathcal{Q}(i)$ is not empty, regardless of whether $P_i$ exceeds $J_i$.
Thus, $s_i$ represents how strongly event $i$ is supported by its surroundings, while $d(i)$ indicates the past event from which ELC may gather information (Section~\ref{sec:elc}).

\subsubsection{Paired Evidence Pooling}
\label{sec:pooling}
Since the network operates on voxels, the event-level evidence $(a_i, s_i)$ is averaged within each voxel to obtain the full-resolution voxel evidence $(A^{0}, S^{0})$.
This evidence must also be passed to the lower resolutions as the encoder downsamples the features.
At these resolutions, a voxel covers a larger region that may contain both target and background, so averaging would dilute the evidence of the few target voxels.
Taking the maximum of $A$ and $S$ separately could combine values from different voxels.
For example, if a noise voxel with a high $A$ and a flickering background voxel with a high $S$ are pooled together, the output would be high in both and resemble a target, although neither voxel belongs to one.
For each output voxel $v$, we therefore select the voxel $j^{*}$ with the largest $A_j S_j$ among its input voxels $\mathcal{C}(v)$ in the downsampling convolution and take its $(A, S)$ pair as in Eq.~\eqref{eq:pool}.
\begin{equation}
j^{*} = \operatorname*{arg\,max}_{j \in \mathcal{C}(v)} A_j S_j, \qquad
(A_v, S_v) = (A_{j^{*}}, S_{j^{*}}).
\label{eq:pool}
\end{equation}
The product $A_j S_j$ is large only when both types of evidence are high in the same voxel, as is typical of target events, so the evidence of the most target-like voxel is carried to the lower resolution.
Ties are broken by the kernel order.

\begin{figure*}[!t]
\centering
\includegraphics[width=\textwidth]{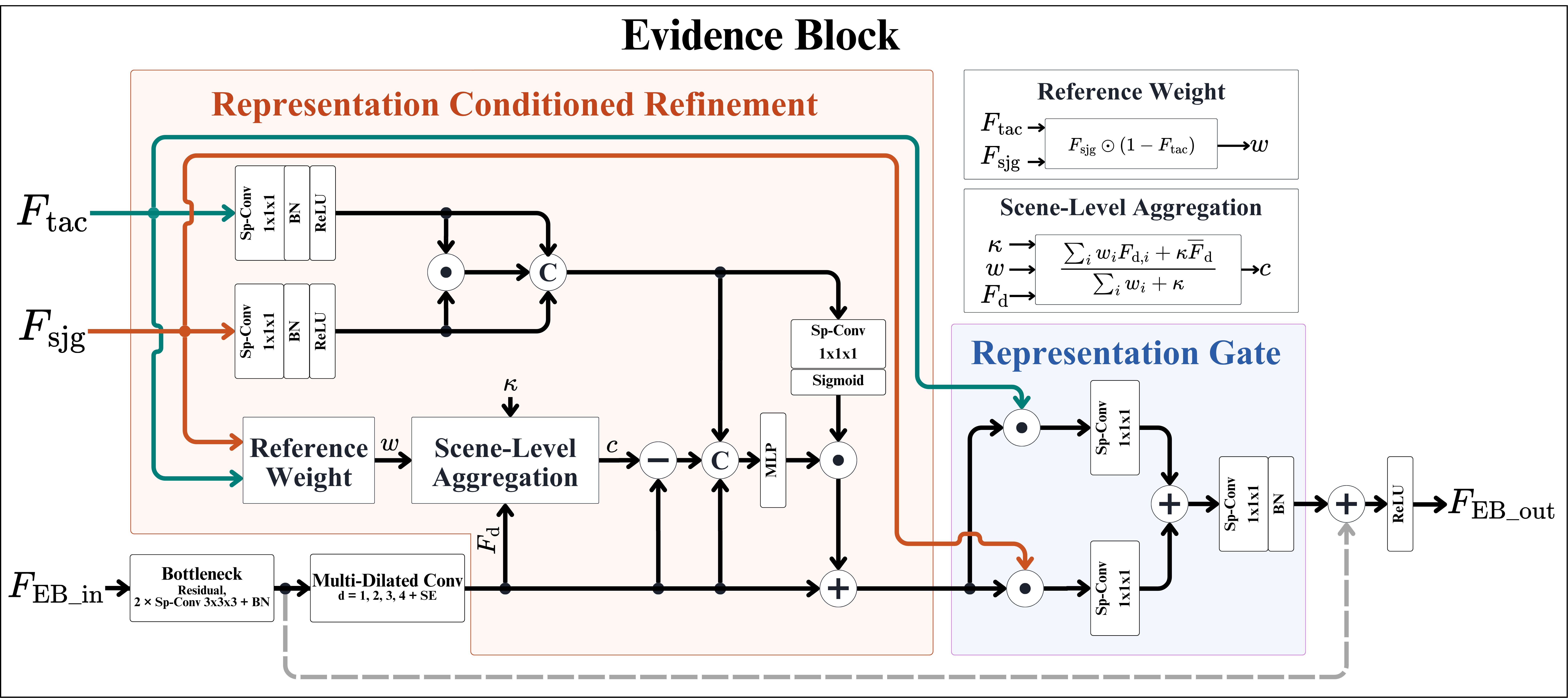}
\caption{Evidence Block. RCR refines the feature $F$ obtained through the Bottleneck and Multi-Dilated operations conditioned on evidence. The difference between each voxel feature and the scene-level reference feature weighted by $(1-A)S$ (scene-relative feature), the feature $F$, and the evidence embedding are concatenated, and an MLP generates the correction. The refinement gate, which takes only the evidence embedding as input, determines how much the correction is applied for each voxel and channel. The representation gate incorporates the refined feature $\tilde{F}$ with a different magnitude for each voxel according to the two types of evidence. $\odot$, $\ominus$, and \textcircled{\scriptsize c} denote element-wise multiplication, subtraction, and concatenation, respectively. $F_{\mathrm{tac}}$ and $F_{\mathrm{sjg}}$ denote $A$ and $S$, respectively, and $F_{\mathrm{d}}$ denotes $F$.}
\label{fig:eb}
\end{figure*}

\subsection{Evidence Block}
\label{sec:eb}
As the resolution is reduced, the few voxels of a tiny target are merged with the surrounding background, so the learned features alone may not clearly separate the two.
The evidence, in contrast, is computed directly from raw events and does not depend on how well the features represent the target.
The Evidence Block therefore keeps the evidence separate from the features and uses it as a reference that controls how the features are refined and integrated.
Every encoder and decoder stage consists of an Evidence Block, as shown in Fig.~\ref{fig:eb}.

We propose two evidence-conditioned operations for this block.
Representation-Conditioned Refinement (RCR) uses the evidence to determine where and how much each feature is corrected, and the representation gate uses it to determine how strongly the refined feature contributes to the block output.
Let $A$ and $S$ denote the evidence $A^{l}$ and $S^{l}$ at the current stage, and let subscripts such as $i$ and $j$ index active voxels at that resolution.
Given the input feature $F_{\mathrm{in}}$, the block computes the output $F_{\mathrm{out}}$ as in Eqs.~\eqref{eq:eb1}--\eqref{eq:ebgate}.
\begin{align}
X &= \mathrm{Bottleneck}(F_{\mathrm{in}}), \qquad
F = \mathrm{MD}(X), \label{eq:eb1}\\
\tilde{F} &= \mathrm{RCR}(F, A, S), \label{eq:eb2}\\
F_{\mathrm{out}} &= \mathrm{Gate}(X, \tilde{F}, A, S). \label{eq:ebgate}
\end{align}
Here, $\mathrm{Gate}$ denotes the representation gate.

The feature $F$ to be refined is extracted by a Bottleneck, which consists of two $3\times3\times3$ submanifold convolutions~\cite{graham} with a residual connection, followed by the Multi-Dilated (MD) module of EV-SpSegNet~\cite{evuav}, which applies $3\times3\times3$ convolutions with dilations 1, 2, 3, and 4 to four channel groups and recalibrates the channels with SE~\cite{senet} between two $1\times1\times1$ convolutions.

\subsubsection{Representation-Conditioned Refinement (RCR)}
\label{sec:rcr}
The features of target voxels may already contain responses from the surrounding background after the preceding convolutions, and scaling them by the evidence changes only their strength, not their content.
Representation-Conditioned Refinement (RCR) therefore corrects the feature $F$ itself based on the evidence before it is integrated into the block output.
It first compares each voxel feature with a reference that summarizes the scene, then generates a correction from this comparison and the evidence, and finally adds the correction with a strength determined by the evidence, as shown in Fig.~\ref{fig:eb}.

\paragraph{Scene-Relative Feature}
The same evidence value can have different meanings depending on the background activity of each scene.
For example, a high $S$ may stand out in a quiet scene but be common in a scene with many flickering lights.
RCR therefore computes a scene-level reference feature $c$ for each scene and compares each voxel feature with it as in Eq.~\eqref{eq:sceneref}.
\begin{gather}
w_i = (1 - A_i)\, S_i, \nonumber\\
c = \frac{\sum_i w_i F_i + \kappa\, \bar{F}}{\sum_i w_i + \kappa}, \qquad
D_i = F_i - c. \label{eq:sceneref}
\end{gather}
The reference weight $w_i$ is large for voxels with a high $S$ but a low $A$, so $c$ emphasizes coherent activity that is less temporally distinctive, such as recurring background activity.
$\bar{F}$ is the average feature, and $\kappa$ is a learnable positive scalar that keeps $c$ close to $\bar{F}$ when the total weight is small.
Both $c$ and $\bar{F}$ are computed for each sample over its active voxels.
The difference $D_i$, called the scene-relative feature, represents how much the feature of voxel $i$ differs from the reference.

\paragraph{Evidence Embedding}
Since the evidence is a single scalar per voxel, it is mapped to the same dimension as the features as in Eq.~\eqref{eq:embed} so that it can affect each channel differently.
\begin{gather}
E^{A}_i = \phi_{A}(A_i), \qquad E^{S}_i = \phi_{S}(S_i), \nonumber\\
E_i = [\,E^{A}_i,\ E^{S}_i,\ E^{A}_i \odot E^{S}_i\,]. \label{eq:embed}
\end{gather}
$\phi_A$ and $\phi_S$ each consist of a $1\times1\times1$ convolution ($1\to C$), BN, and ReLU, where $C$ is the number of feature channels.
The element-wise product lets the network directly use the interaction between the two types of evidence.

\paragraph{Refinement and Gating}
The correction $R_i$ is generated from the feature, the scene-relative feature, and the evidence embedding, and it is scaled by the refinement gate $g_i$ as in Eq.~\eqref{eq:rcr}.
\begin{gather}
R_i = \phi_{r}\!\left([\,F_i,\; D_i,\; E_i\,]\right), \qquad
g_i = \mathrm{Sigmoid}\!\left(W_{g} E_i + b_{g}\right), \nonumber\\
\tilde{F}_i = F_i + g_i \odot R_i. \label{eq:rcr}
\end{gather}
$\phi_r$ is an MLP of two $1\times1\times1$ convolutions ($5C\to C\to C$) with BN and ReLU between them, and $W_{g}$ and $b_{g}$ are the weight and bias of a $1\times1\times1$ convolution.
The gate $g_i \in (0,1)^{C}$ takes only the evidence as input, so the strength of the correction is determined by the evidence rather than by the features being corrected.
The last layer of $\phi_r$ is initialized to zero, so that RCR starts from $\tilde{F}=F$.

\subsubsection{Representation Gate}
Since background voxels far outnumber target voxels, passing on all refined features equally may let background responses mix into the target features again in the subsequent convolutions.
The representation gate therefore uses the evidence to control how strongly the refined feature $\tilde{F}$ of each voxel contributes to the block output as in Eqs.~\eqref{eq:eb3} and~\eqref{eq:eb4}.
\begin{align}
G &= W_{A}(A \odot \tilde{F}) + W_{S}(S \odot \tilde{F}), \label{eq:eb3}\\
F_{\mathrm{out}} &= \mathrm{ReLU}\bigl( X + \mathrm{BN}(W_{o} G) \bigr). \label{eq:eb4}
\end{align}
Here, $\odot$ multiplies all channels of each voxel feature by the scalar evidence of that voxel, and $W_{A}$, $W_{S}$, and $W_{o}$ are $1\times1\times1$ convolutions.
Because $A$ and $S$ lie in $[0,1]$, they directly serve as weights for each voxel.
They are applied separately with different transforms because they respond to different types of background activity.
Since the evidence may be low even for some target voxels, the result is added to the feature $X$ through a residual connection, which preserves the bottleneck feature even when both $A$ and $S$ are zero.
The refinement gate in RCR controls the correction applied to the feature, whereas the representation gate controls how strongly the refined feature contributes to the block output.

\subsection{Evidence-Linked Convolution}
\label{sec:elc}
Submanifold convolution~\cite{graham} exchanges information only among active voxels within the kernel.
Since target events occur sparsely and each full-resolution voxel covers only $1\,\mathrm{ms}$, voxels of the same target often lie outside each other's kernels.
We propose Evidence-Linked Convolution (ELC), which connects such voxels using the support relations identified by SJG.

This limitation of the kernel is most severe at full resolution, where voxels are finest and related events are spread over distant voxels.
We therefore apply ELC at full resolution, in the Evidence-Linked Block placed immediately before the full-resolution decoder stage.
The block takes $F_{\mathrm{up}}^{0}$, the concatenation of the full-resolution encoder feature and the upsampled decoder feature, and computes the decoder input $F_{\mathrm{dec}}^{0}$ as in Eq.~\eqref{eq:elb}.
\begin{equation}
\begin{aligned}
X_{\mathrm{elb}} &= \mathrm{Bottleneck}_{\mathrm{ELC}}(F_{\mathrm{up}}^{0}), \\
F_{\mathrm{dec}}^{0} &= X_{\mathrm{elb}} + \mathrm{MD}_{\mathrm{ELC}}(X_{\mathrm{elb}}).
\end{aligned}
\label{eq:elb}
\end{equation}
Here, $\mathrm{Bottleneck}_{\mathrm{ELC}}$ and $\mathrm{MD}_{\mathrm{ELC}}$ are the Bottleneck and MD module in Section~\ref{sec:eb} with all submanifold convolutions replaced by ELC.

Each ELC adds information from a linked voxel to the output of an ordinary submanifold convolution in three steps.
It first selects a donor for each voxel using the support relations of SJG, then gathers the donor feature according to TAC, and finally scales the gathered feature by the link confidence before adding it to the convolution output.

\subsubsection{SJG Link Donor Selection}
The donor $d(i)$ recorded in SJG is the past event that gives event $i$ the strongest propagated support, so the two events are likely to be related.
ELC converts this relation into a link between voxels, where the voxel containing event $i$ is the receiver $r$ and the voxel containing $d(i)$ is the donor $d$.
Links within the same voxel and links whose donor is not in the network input are excluded.
The links thus follow the support relations between events rather than a fixed kernel shape, and which voxels to connect does not need to be learned.

\subsubsection{TAC-Gated Gather}
Recurring background activity can also form strong support relations.
ELC therefore uses the TAC of the donor to decide whether its feature is gathered as in Eq.~\eqref{eq:elc_agg}.
\begin{equation}
F_{\mathrm{gather},r} = \frac{\sum_{d \in \mathcal{D}(r)} N_{rd}\, A_d\, F_{\mathrm{in},d}}{\sum_{d \in \mathcal{D}(r)} N_{rd}\, A_d}.
\label{eq:elc_agg}
\end{equation}
Here, $F_{\mathrm{in}}$ is the input feature of the convolution, $\mathcal{D}(r)$ is the set of donor voxels of $r$, $N_{rd}$ is the number of events in $r$ whose donor lies in $d$, and $A_d$ is the voxel evidence $A^{0}$ of the donor.
If no donor has a positive $A_d$, $F_{\mathrm{gather},r}$ is set to zero.
Since a receiver has a single donor voxel in almost all cases, $F_{\mathrm{gather},r}$ equals $F_{\mathrm{in},d}$ when $A_d > 0$ and zero when $A_d = 0$. TAC thus acts as a gate that either passes or blocks the donor feature.
When a receiver has multiple donors, TAC and $N_{rd}$ jointly determine their relative contributions.

\subsubsection{Link Confidence}
Even a donor with a positive TAC may not be relevant to the receiver.
ELC therefore computes the link confidence $\gamma_r$ from the similarity between the two features and uses it to scale the gathered feature as in Eqs.~\eqref{eq:elc_gamma} and~\eqref{eq:elc}.
\begin{align}
\gamma_r &= \mathrm{ReLU}\bigl(\cos(W_{q} F_{\mathrm{in},r},\ W_{k} F_{\mathrm{gather},r})\bigr), \label{eq:elc_gamma}\\
F_{\mathrm{elc},r} &= \mathrm{SubMConv}(F_{\mathrm{in}})_r + \gamma_r\, W_{v} F_{\mathrm{gather},r}. \label{eq:elc}
\end{align}
Here, $W_{q}$, $W_{k}$, and $W_{v}$ are $1\times1\times1$ convolutions, and $F_{\mathrm{elc}}$ is the output of ELC.
A donor feature that is dissimilar to the receiver feature thus contributes little or nothing.
$W_{q}$ and $W_{k}$ are initialized to the identity and $W_{v}$ to zero, so that ELC starts from an ordinary submanifold convolution.

\subsection{Training Objective}
DualRepNet is trained with an event-level binary cross-entropy loss.
Since events close in space and time tend to share the same label, we adopt the weighting of the spatiotemporal correlation loss~\cite{evuav}, which scales the loss of each event according to the predictions in its neighborhood as in Eqs.~\eqref{eq:loss} and~\eqref{eq:loss_weight}.
\begin{equation}
\mathcal{L} = -\frac{1}{N_e}\sum_{i}
\begin{cases}
\lambda_i \log \hat{y}_i, & y_i = 1,\\
(1-\lambda_i)\log(1-\hat{y}_i), & y_i = 0,
\end{cases}
\label{eq:loss}
\end{equation}
\begin{equation}
\lambda_i = \mathrm{Sigmoid}\bigl(z_{v(i)} - \bar{z}\bigr).
\label{eq:loss_weight}
\end{equation}
Here, $N_e$ is the number of events, $y_i$ is the ground-truth label of event $i$, and $\hat{y}_i$ is the predicted probability of the voxel $v(i)$ containing it.
$z_v$ is the sum of the predicted probabilities over the $3\times3\times5$ neighborhood of voxel $v$, and $\bar{z}$ is the average of $z_v$ over the active voxels in the batch.
The loss thus gives larger weights to target events in regions with high predicted probabilities and to background events in regions with low ones, which is intended to encourage spatiotemporally consistent predictions.
No gradient is propagated through $\lambda_i$, and no auxiliary loss is used.
The weighting follows the official implementation of~\cite{evuav}.

\section{Experiments}
\label{sec:exp}
\begin{table*}[!t]
\renewcommand{\arraystretch}{1.15}
\caption{Quantitative comparison on the EV-UAV test set. Bold indicates the best result and underline the second-best result. The results of the compared methods are taken from~\cite{evuav,atrtam,pact,sptoponet}. The runtime of the proposed method excludes preprocessing, which is reported in Section~\ref{sec:complexity}.}
\label{tab:sota}
\centering
\resizebox{\textwidth}{!}{%
\begin{tabular}{l|l|l|l|cccccc}
\toprule
Method & Publication & Event Rep. & Temporal & IoU (\%)$\uparrow$ & ACC (\%)$\uparrow$ & Pd (\%)$\uparrow$ & Fa ($\times10^{-4}$)$\downarrow$ & \#Params$\downarrow$ & Runtime (ms)$\downarrow$ \\
\midrule
SSD~\cite{ssd} & ECCV 2016 & Event Count & No & 25.31 & 28.56 & 26.31 & 486.63 & 25.2M & 2113 \\
Faster R-CNN~\cite{fasterrcnn} & TPAMI 2017 & Event Count & No & 26.93 & 29.68 & 27.39 & 689.68 & 41.2M & 3962 \\
Deformable DETR~\cite{detr} & ICLR 2021 & Event Count & No & 30.35 & 33.63 & 31.64 & 631.37 & 39.8M & 3136 \\
YOLOv10-S~\cite{yolov10} & NeurIPS 2024 & Event Count & No & 32.55 & 33.39 & 32.18 & 589.67 & 7.3M & 1627 \\
\midrule
EMS-YOLO~\cite{emsyolo} & ICCV 2023 & SNN & Yes & 36.77 & 42.92 & 50.68 & 112.36 & 3.3M & 1229 \\
Spike-YOLO~\cite{spikeyolo} & ECCV 2024 & SNN & Yes & 43.94 & 48.26 & 59.62 & 55.38 & 69.0M & 1883 \\
GET~\cite{get} & ICCV 2023 & Group Token & Yes & 40.31 & 48.91 & 60.73 & 46.35 & 18.4M & 2168 \\
RED~\cite{red} & NeurIPS 2020 & Voxel Grid & Yes & 35.99 & 45.54 & 53.76 & 102.27 & 24.1M & 3427 \\
RVT~\cite{rvt} & CVPR 2023 & Voxel Grid & Yes & 43.21 & 51.38 & 60.35 & 55.68 & 9.9M & 1737 \\
SAST~\cite{sast} & CVPR 2024 & Voxel Grid & Yes & 34.31 & 40.22 & 51.21 & 150.32 & 18.5M & 3075 \\
\midrule
KPConv~\cite{kpconv} & ICCV 2019 & Points & Yes & 48.19 & 57.28 & 68.59 & 16.32 & 50.1M & 562 \\
RandLA-Net~\cite{randla} & CVPR 2020 & Points & Yes & 50.32 & 59.29 & 70.56 & 6.95 & \textbf{1.2M} & 353 \\
COSeg~\cite{coseg} & CVPR 2024 & Points & Yes & 51.89 & 60.93 & 71.32 & 9.21 & 23.4M & 364 \\
EV-SpSegNet~\cite{evuav} & ICCV 2025 & Points & Yes & 55.18 & 65.02 & 77.53 & 1.63 & 4.0M & \textbf{36} \\
ATR-TAM~\cite{atrtam} & Mathematics 2026 & Points & Yes & 65.74 & 70.59 & 82.22 & \underline{0.61} & \textbf{1.2M} & \underline{38} \\
SpTopoNet~\cite{sptoponet} & CVPR 2026 & Points & Yes & 66.62 & 74.43 & 83.36 & 1.29 & 4.4M & 57 \\
PACT~\cite{pact} & ECCV 2026 & Points & Yes & \underline{75.90} & \underline{80.05} & \textbf{91.84} & 0.76 & \underline{2.9M} & 58 \\
\midrule
DualRepNet (Ours) & -- & Points & Yes & \textbf{87.19} & \textbf{90.93} & \underline{91.18} & \textbf{0.26} & \textbf{1.2M} & 59 \\
\bottomrule
\end{tabular}}
\end{table*}

\subsection{Experimental Settings}
\subsubsection{Dataset}
EV-UAV~\cite{evuav} is a tiny UAV segmentation dataset captured with a $346\times260$ event camera, and it consists of 147 sequences with more than 2.3 million event-level labels.
The average target size is $6.8\times5.4$ pixels, and the sequences include complex backgrounds and diverse illumination conditions.
We follow the official split of 99 training, 24 validation, and 24 test sequences.

\subsubsection{Implementation Details}
Each training sample is an entire sequence, and the voxel grid is $352\times288\times8192$.
The input feature of each voxel has four channels, namely the averages of the normalized coordinates $(x, y, t)$ and the polarity of the events belonging to the voxel.
The encoder stages have 12, 24, 48, and 48 channels, and downsampling is performed by sparse convolution with stride $(2,2,4)$.
We train the network for 50 epochs with Adam (learning rate $10^{-3}$) and StepLR (multiplying by 0.1 every 10 epochs), with a batch size of 2, on an NVIDIA RTX 3090 GPU.
For samples containing more than $10^5$ events, $10^5$ events are uniformly sampled during training according to a fixed sampling plan.
At evaluation, all events of each sequence are used.
The evidence is always computed from all of these events, before the sampling for training.
For TAC, we use $r_A=3$~px, $\delta=25$~ms, and $M=80$, which gives an anchor range of $\pm 2$~s.
For SJG, we use $\sigma_s=3$~px, $\sigma_t=50$~ms, $\sigma'_t=25$~ms, and $K=3$.
The evidence hyperparameters and the module initialization in Section~\ref{sec:method} are kept identical across all experiments.
All results are reported on the test set using the model with the highest validation IoU.
\subsubsection{Evaluation Metrics}
Following the official EV-UAV evaluation protocol~\cite{evuav}, event-level segmentation is evaluated with IoU $=\mathrm{TP}/(\mathrm{TP}+\mathrm{FP}+\mathrm{FN})$ and ACC $=\mathrm{TP}/(\mathrm{TP}+\mathrm{FN})$, where TP, FP, and FN are counted at the event level, so ACC measures the recall of target events.
Target localization is evaluated with the probability of detection Pd and the false alarm rate Fa in units of 50~ms frames.
For the proposed method, Pd and Fa are computed with the originally released EV-UAV evaluation code.
An event is judged positive when its predicted probability is 0.9 or higher.

\subsection{Comparison with Existing Methods}
The compared methods are divided into three groups, and recent methods are selected from each group.
The first group consists of frame-based general object detectors, including SSD~\cite{ssd}, Faster R-CNN~\cite{fasterrcnn}, Deformable DETR~\cite{detr}, and YOLOv10~\cite{yolov10}, which take event frames accumulated over 50~ms as input.
The second group consists of event-based detectors, including RVT~\cite{rvt}, SAST~\cite{sast}, GET~\cite{get}, and RED~\cite{red}, which use voxel grid or token representations, and the spiking network-based EMS-YOLO~\cite{emsyolo} and Spike-YOLO~\cite{spikeyolo}.
The third group consists of point cloud-based segmentation methods, including KPConv~\cite{kpconv}, RandLA-Net~\cite{randla}, COSeg~\cite{coseg}, EV-SpSegNet~\cite{evuav}, ATR-TAM~\cite{atrtam}, SpTopoNet~\cite{sptoponet}, and PACT~\cite{pact}.
All methods are evaluated on the official split with the same raw event streams, labels, and metrics, and each method uses its own event representation.
For the compared methods, we use the results reported under this protocol~\cite{evuav,atrtam,pact,sptoponet}.

\subsubsection{Quantitative Comparison}
As shown in Table~\ref{tab:sota}, the frame-based detectors show the lowest performance, because accumulating events in 50~ms units removes the temporal information within each interval and buries targets only a few pixels in size in background activity.
Event-based detectors make better use of temporal information, but their Fa remains high, above $46\times10^{-4}$.
Among the compared methods, point-based segmentation methods perform best. In particular, SpTopoNet and PACT, which reflect the topological structure and motion of target trajectories, raise the IoU to 66.62\% and 75.90\%, respectively.

The proposed method achieves an IoU of 87.19\% and an ACC of 90.93\%, outperforming PACT, the strongest compared method, by 11.29 and 10.88 percentage points, respectively.
Although its Pd is slightly lower than that of PACT (91.18\% versus 91.84\%), the improvement in ACC corresponds to a relative reduction of 54.5\% in the rate of missed target events.
This indicates that the proposed method recovers a larger fraction of the target events while detecting targets at a comparable rate.
In addition, its Fa of 0.26 is 65.8\% lower than that of PACT (0.76), and it uses about 60\% fewer parameters than PACT (1.2M versus 2.9M).

\subsubsection{Qualitative Comparison}
\begin{figure*}[!t]
\centering
\includegraphics[width=0.92\textwidth]{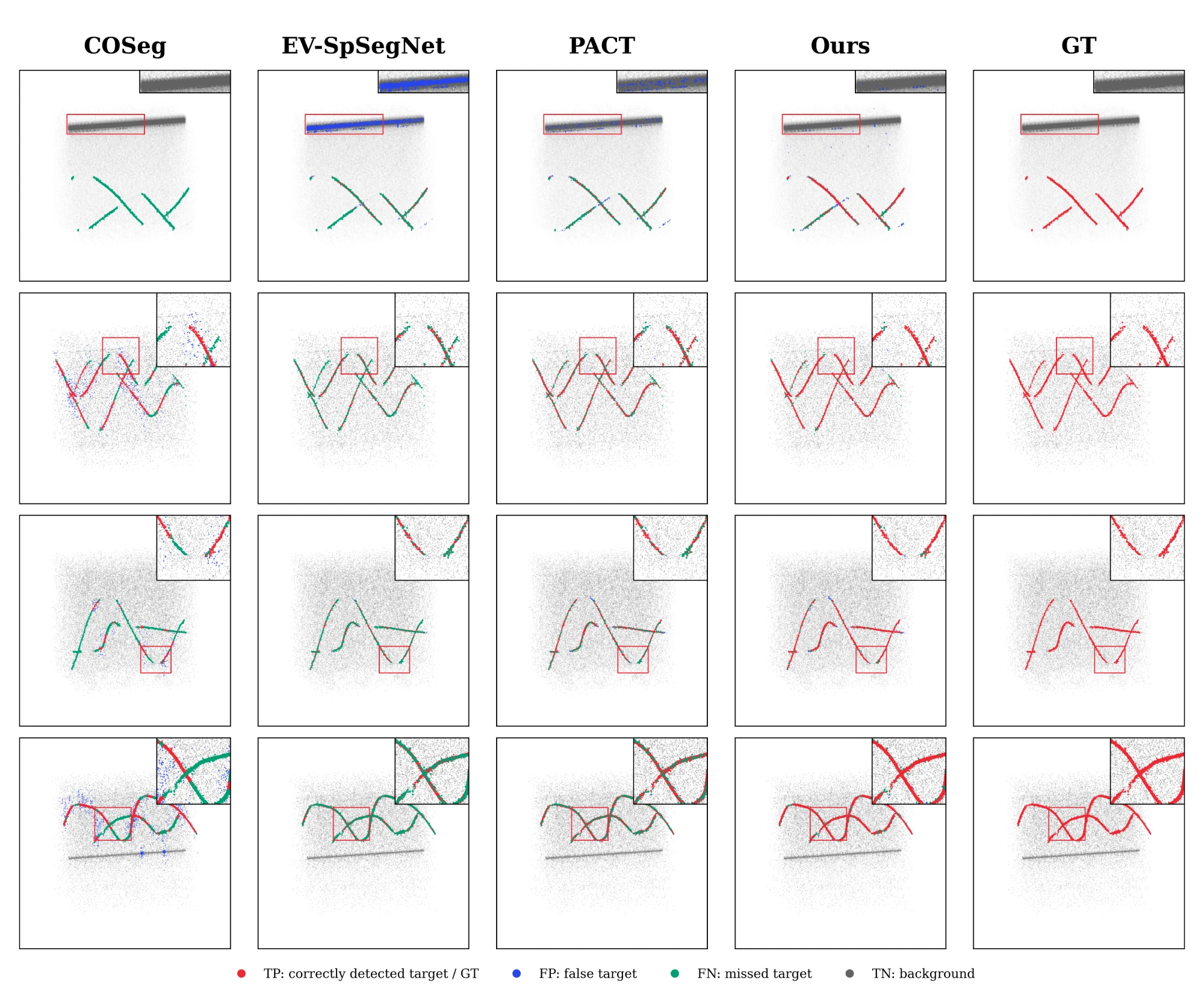}
\caption{Qualitative comparison on the EV-UAV test set. Each row shows one test sequence, and the last column shows the ground truth (GT). Red, blue, green, and gray denote correctly detected target events, false alarms, missed target events, and background events, respectively. The region in the red box is enlarged in the upper-right corner of each panel.}
\label{fig:qual}
\end{figure*}

Fig.~\ref{fig:qual} compares the results on four test sequences.
The first row contains a dense background structure that remains active throughout the sequence.
EV-SpSegNet classifies a large part of it as targets, and PACT also produces false alarms on it, whereas the proposed method leaves only a few.
COSeg produces no visible false alarms on this structure but misses nearly all target events.
In the other rows, EV-SpSegNet and PACT detect the trajectories only partially, with missed events scattered along them, while COSeg misses entire segments and produces false alarms around the trajectories.
The proposed method recovers the trajectories more continuously, even where two of them cross, as in the fourth row.
These results are consistent with the roles of the two types of evidence, as TAC is low for continuously active background and SJG is high for spatiotemporally coherent events.
Detecting target events near the endpoints of trajectories, where the available spatiotemporal context is limited, remains challenging for all compared methods.

\subsection{Ablation Study}
\label{sec:ablation}
In each ablation, only the examined component is changed, and the rest of the network, the training setting, and the evaluation are the same as those of the full model.
The ablations follow the order of the proposed method, that is, the overall architecture, the Evidence Block, and ELC.

\begin{table}[!t]
\renewcommand{\arraystretch}{1.15}
\caption{Ablation of the overall architecture on the EV-UAV~\cite{evuav} test set. Plain Block is the Evidence Block without RCR and the representation gate, and Evidence Concat. concatenates $A$ and $S$ to its input at every stage. Without ELC, submanifold convolution is used in its place. In Tables~\ref{tab:component}--\ref{tab:elccomp}, IoU, ACC, and Pd are in \%, Fa is in units of $\times10^{-4}$, and bold and underline indicate the best and second-best results, respectively.}
\label{tab:component}
\centering
\setlength{\tabcolsep}{3pt}
\begin{tabular}{l|c|cccc}
\toprule
Block & ELC & IoU$\uparrow$ & ACC$\uparrow$ & Pd$\uparrow$ & Fa$\downarrow$ \\
\midrule
Plain Block & $\times$ & 68.98 & 72.38 & 83.26 & 0.29 \\
Plain Block & \checkmark & 78.01 & 83.20 & 86.57 & 0.30 \\
Plain Block + Evidence Concat. & $\times$ & 80.13 & 84.40 & 84.54 & 0.33 \\
Plain Block + Evidence Concat. & \checkmark & \underline{85.44} & \underline{89.44} & \underline{89.61} & \underline{0.27} \\
Evidence Block & $\times$ & 81.72 & 85.31 & 87.17 & 0.28 \\
Evidence Block (Ours) & \checkmark & \textbf{87.19} & \textbf{90.93} & \textbf{91.18} & \textbf{0.26} \\
\bottomrule
\end{tabular}
\end{table}

\subsubsection[Overall Architecture]{Overall Architecture\nocolon}
\paragraph{Component Analysis of the Overall Architecture}
Table~\ref{tab:component} shows the contribution of each component.
The first row is the baseline, which uses the same backbone without any evidence.
Delivering the evidence through the Evidence Blocks at every stage improves the IoU from 68.98\% to 81.72\%.
Concatenating the evidence to the features at every stage also improves the IoU to 80.13\%, which indicates that the evidence itself is informative for segmentation.
The Evidence Block outperforms this simple concatenation by 1.59 and 1.75 percentage points without and with the Evidence-Linked Block, respectively, which suggests that using the evidence as a condition is more effective than using it as additional input channels.
ELC alone also improves the IoU to 78.01\%, which suggests that exchanging information through the evidence links is effective even without the Evidence Block.
ELC increases the IoU by 9.03, 5.31, and 5.47 percentage points with the Plain Block, the concatenation, and the Evidence Block, respectively.
Compared with the baseline, the full model improves the IoU, ACC, and Pd by 18.21, 18.55, and 7.92 percentage points, respectively.
This improvement is achieved while keeping Fa slightly lower than that of the baseline, which suggests that the proposed components improve the recovery of target events without increasing false alarms.

\begin{table}[!t]
\renewcommand{\arraystretch}{1.15}
\caption{Ablation of the evidence representations used in the Evidence Blocks on EV-UAV~\cite{evuav}. Temporal and Spatial denote the evidence used as $A$ and $S$, respectively. Constant denotes evidence fixed to 1, and when $A$ is constant, the reference $c$ in RCR reduces to $\bar{F}$. Time Surface and Event Density are used in place of TAC and SJG, respectively. Time Surface averages $\exp(-\Delta t/50\,\mathrm{ms})$ over the pixels within the same radius as TAC (3~px), where $\Delta t$ is the time elapsed since the latest past event at each pixel, and is normalized by its 99th percentile on the training set. Event Density counts the $n$ past events within the same window as SJG (9~px and 150~ms) and is normalized as $n/(n+3)$. In all settings, ELC uses the original SJG links and TAC weights.}
\label{tab:evtype}
\centering
\setlength{\tabcolsep}{4pt}
\begin{tabular}{l|l|cccc}
\toprule
Temporal & Spatial & IoU$\uparrow$ & ACC$\uparrow$ & Pd$\uparrow$ & Fa$\downarrow$ \\
\midrule
Constant & Constant & 75.46 & 80.20 & 85.25 & 0.32 \\
Constant & SJG & 78.49 & 82.97 & 88.10 & 0.38 \\
\midrule
Time Surface & Event Density & 67.35 & 80.10 & 84.43 & 2.21 \\
Time Surface & SJG & 74.28 & 81.57 & 84.53 & 1.07 \\
\midrule
TAC & Constant & 84.21 & \underline{89.24} & \underline{89.35} & 0.47 \\
TAC & Event Density & \underline{85.85} & 89.17 & 89.17 & \textbf{0.22} \\
TAC & SJG (Ours) & \textbf{87.19} & \textbf{90.93} & \textbf{91.18} & \underline{0.26} \\
\bottomrule
\end{tabular}
\end{table}

\begin{figure}[!t]
\centering
\includegraphics[width=\columnwidth]{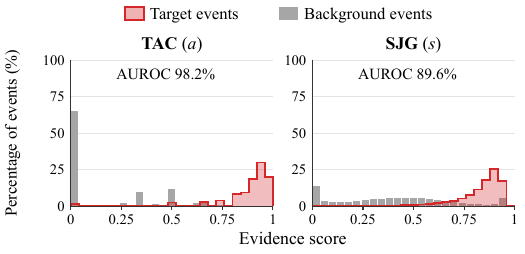}
\caption{Distributions of the TAC and SJG scores for target and background events on the EV-UAV test set. Percentages are computed separately for target and background events. The AUROC is obtained by using each score alone to separate target events from background events.}
\label{fig:evidence_dist}
\end{figure}

\paragraph{Effect of the Evidence Representations}
Before evaluating the evidence in the network, we examine how well each type of evidence separates target events from background events by itself, using the area under the ROC curve (AUROC).
As shown in Fig.~\ref{fig:evidence_dist}, target events are concentrated at high values of both $a$ and $s$.
However, $s$ is less discriminative than $a$ since it also takes high values for some spatiotemporally coherent background, whereas $a$ is close to zero for at least half of the background events.
These results show that both types of evidence distinguish target events from background before any learning.

Table~\ref{tab:evtype} evaluates the two types of evidence used in the Evidence Blocks.
Since ELC uses the same links and TAC weights in all settings, this comparison isolates the role of the evidence in paired evidence pooling, RCR, and the representation gate.
Each type of evidence alone improves the IoU over Constant, by 3.03 percentage points for SJG and 8.75 percentage points for TAC.
Using both gives the highest IoU, ACC, and Pd and a lower Fa than either type alone, and SJG further improves the IoU by 2.98 percentage points on top of TAC.
Thus, each type of evidence contributes, and the two are most effective when used together.
Replacing TAC with Time Surface lowers the IoU to 74.28\% and increases the Fa to 1.07, possibly because Time Surface reflects only how recent the events are and does not separate targets from continuously active background.
Replacing SJG with Event Density gives the lowest Fa of 0.22 but lowers the IoU to 85.85\%, which suggests that the joint support of several pixels is more informative than the number of neighboring events.

\begin{table}[!t]
\renewcommand{\arraystretch}{1.15}
\caption{Ablation of the stages that use the Evidence Block on EV-UAV~\cite{evuav}. ELC is used in all settings. The stages without the Evidence Block use the Plain Block in Table~\ref{tab:component}, and None is identical to the Plain Block with the Evidence-Linked Block.}
\label{tab:stage}
\centering
\begin{tabular}{l|cccc}
\toprule
Stage & IoU$\uparrow$ & ACC$\uparrow$ & Pd$\uparrow$ & Fa$\downarrow$ \\
\midrule
None & 78.01 & 83.20 & 86.57 & 0.30 \\
Encoder only & \underline{84.84} & \underline{88.83} & 87.20 & \textbf{0.25} \\
Decoder only & 83.77 & 87.32 & \underline{87.83} & 0.27 \\
All (Ours) & \textbf{87.19} & \textbf{90.93} & \textbf{91.18} & \underline{0.26} \\
\bottomrule
\end{tabular}
\end{table}

\paragraph{Effect of the Evidence Block Stages}
Table~\ref{tab:stage} varies the stages that use the Evidence Block while keeping ELC.
Using the Evidence Block only in the encoder or only in the decoder improves the IoU to 84.84\% and 83.77\%, respectively, and using it in all stages gives the highest IoU of 87.19\%.
This supports providing the evidence in both the encoder and the decoder rather than in only one of them.

\begin{table}[!t]
\renewcommand{\arraystretch}{1.15}
\caption{Ablation of the evidence pooling method in the encoder on EV-UAV~\cite{evuav}. Only the pooling method is changed. Average takes the mean of $A$ and $S$, Independent max takes the maximum of $A$ and $S$ separately, Top-3 averages $A$ and $S$ over the three voxels with the largest $A_jS_j$ (or over all valid voxels if fewer than three), and $\max(A,S)$ selects the voxel with the largest $\max(A_j,S_j)$. Paired is the proposed pooling, which takes the $(A,S)$ pair of the voxel with the largest $A_jS_j$.}
\label{tab:pooling}
\centering
\begin{tabular}{l|cccc}
\toprule
Pooling & IoU$\uparrow$ & ACC$\uparrow$ & Pd$\uparrow$ & Fa$\downarrow$ \\
\midrule
Average & 85.48 & 89.91 & \underline{90.24} & 0.33 \\
Independent max & 84.06 & \underline{90.69} & 89.54 & 0.58 \\
Top-3 & \underline{86.18} & 90.54 & 84.72 & 0.41 \\
$\max(A,S)$ & 85.84 & 89.06 & 89.88 & \textbf{0.23} \\
Paired (Ours) & \textbf{87.19} & \textbf{90.93} & \textbf{91.18} & \underline{0.26} \\
\bottomrule
\end{tabular}
\end{table}

\paragraph{Effect of the Evidence Pooling Method}
Table~\ref{tab:pooling} compares paired evidence pooling with other ways of transferring the evidence to lower resolutions.
Average pooling lowers the IoU to 85.48\%, which is consistent with the dilution of target evidence present in only a few voxels.
Independent max gives the highest Fa of 0.58, which suggests that pairing values that come from different voxels can make background regions appear to have both properties.
Top-3 gives the second-highest IoU of 86.18\% but the lowest Pd of 84.72\%, indicating that it misses more targets than the other pooling methods.
Selecting a voxel by $\max(A,S)$ gives the lowest Fa but a lower IoU, possibly because a voxel with only one strong type of evidence can be selected.
Paired evidence pooling achieves the highest IoU, ACC, and Pd among the evaluated strategies.
The comparison with independent max shows the importance of preserving the correspondence between the two types of evidence, and the comparison with $\max(A,S)$ shows the benefit of selecting the voxel by their joint strength.

\begin{table}[!t]
\renewcommand{\arraystretch}{1.15}
\caption{Ablation of the Evidence Block components on EV-UAV~\cite{evuav}. The left column indicates what is ablated in each group. Refinement and Integration denote how the feature is refined with the evidence and how the refined feature is integrated with the evidence, respectively. Without refinement (None), $\tilde{F}=F$, and without integration (None), $\tilde{F}$ is passed directly to $W_o$. RCR ($g=1$) removes the refinement gate, and SFT-style replaces RCR with $\tilde{F}=(1+\alpha)\odot F+\beta$, where $\alpha$ and $\beta$ are predicted only from the evidence embedding $E$. Add, Concat, and Cross-attention replace the representation gate (Gate). Cross-attention uses $\tilde{F}$ as the query and $E^{A}$ and $E^{S}$ of the same voxel as the keys and values. ELC is used in all settings. The first row (None, None) is identical to the Plain Block with the Evidence-Linked Block in Table~\ref{tab:component}, and the last row is the full DualRepNet.}
\label{tab:ebcomp}
\centering
\setlength{\tabcolsep}{3pt}
\begin{tabular}{l|l|l|cccc}
\toprule
Ablation & Refinement & Integration & IoU$\uparrow$ & ACC$\uparrow$ & Pd$\uparrow$ & Fa$\downarrow$ \\
\midrule
Component & None & None & 78.01 & 83.20 & 86.57 & 0.30 \\
removal & None & Gate & 82.52 & 86.85 & 88.43 & 0.33 \\
& RCR & None & 82.09 & 85.99 & \underline{90.15} & 0.28 \\
\midrule
Refinement & RCR ($g=1$) & Gate & \underline{84.81} & 88.26 & 87.83 & 0.29 \\
method & SFT-style & Gate & 84.55 & \underline{89.15} & 89.21 & 0.30 \\
\midrule
Integration & RCR & Add & 80.26 & 84.53 & 87.85 & 0.27 \\
method & RCR & Concat & 83.49 & 86.36 & 86.13 & \textbf{0.18} \\
& RCR & Cross-attention & 84.77 & 88.07 & 88.98 & \underline{0.24} \\
\midrule
Full model & RCR & Gate (Ours) & \textbf{87.19} & \textbf{90.93} & \textbf{91.18} & 0.26 \\
\bottomrule
\end{tabular}
\end{table}

\subsubsection[Evidence Block]{Evidence Block\nocolon}
\paragraph{Component Analysis of the Evidence Block}
Table~\ref{tab:ebcomp} evaluates RCR and the representation gate in the Evidence Block.
RCR alone and the representation gate alone improve the IoU from 78.01\% to 82.09\% and 82.52\%, respectively, and using both raises it to 87.19\%.
Removing the refinement gate and replacing RCR with SFT-style modulation lower the IoU to 84.81\% and 84.55\%, respectively.
Replacing the representation gate with addition, concatenation, and cross-attention lowers the IoU to 80.26\%, 83.49\%, and 84.77\%, respectively.
Concatenation gives the lowest Fa of 0.18, but its IoU, ACC, and Pd are lower than those of the representation gate.

\begin{table}[!t]
\renewcommand{\arraystretch}{1.15}
\caption{Ablation of the scene-level reference feature $c$ in RCR on EV-UAV~\cite{evuav}. The left column indicates what is ablated in each group. Scope denotes the region over which the reference is computed, and Weight denotes $w_i$. None removes the scene-relative feature $D$ from the input of $\phi_r$. Local, Regional, and Scene compute both $c$ and $\bar{F}$ over the surrounding $3\times3\times3$ voxels, the surrounding $3\times3$ voxels in space over the entire time span, and all voxels of the sample, respectively. Uniform uses $w_i=1$, which reduces $c$ to the per-sample mean of the features. The last row is the proposed reference in Eq.~\eqref{eq:sceneref}.}
\label{tab:reference}
\centering
\setlength{\tabcolsep}{3pt}
\begin{tabular}{l|l|l|cccc}
\toprule
Ablation & Scope & Weight $w_i$ & IoU$\uparrow$ & ACC$\uparrow$ & Pd$\uparrow$ & Fa$\downarrow$ \\
\midrule
Removal & None & -- & 84.32 & 88.71 & 89.90 & 0.32 \\
\midrule
Scope & Local & $(1-A)\cdot S$ & 86.17 & 89.69 & 89.94 & \underline{0.25} \\
& Regional & $(1-A)\cdot S$ & 85.74 & 89.97 & 89.98 & 0.27 \\
\midrule
Weight & Scene & Uniform & 85.97 & 89.27 & 89.17 & \textbf{0.23} \\
& Scene & $1-A$ & 86.04 & 89.82 & \underline{90.44} & 0.26 \\
& Scene & $S$ & 84.62 & 87.85 & 88.58 & \underline{0.25} \\
& Scene & $A\cdot S$ & \underline{86.37} & \underline{90.03} & 89.21 & 0.27 \\
\midrule
Full model & Scene & $(1-A)\cdot S$ (Ours) & \textbf{87.19} & \textbf{90.93} & \textbf{91.18} & 0.26 \\
\bottomrule
\end{tabular}
\end{table}

\paragraph{Effect of the Scene-Level Reference in RCR}
Table~\ref{tab:reference} compares the scopes and weights used to compute the scene-level reference feature in Eq.~\eqref{eq:sceneref}.
Computing the reference over local and regional neighborhoods improves the IoU from 84.32\% to 86.17\% and 85.74\%, respectively, and using the entire scene gives the highest IoU of 87.19\%.
This suggests that a scene-wide reference is more useful for refinement than one computed from the surroundings of each voxel.
A uniform reference already improves the IoU from 84.32\% to 85.97\%, which shows that the scene-relative feature is a useful condition for refinement.
Weighting the reference by $S$ alone yields only a limited improvement, which suggests that local spatiotemporal coherence alone is insufficient for identifying representative scene activity.
The proposed weighting $(1-A)S$ achieves the highest IoU, ACC, and Pd, outperforming the uniform and $A\cdot S$ weightings by 1.22 and 0.82 percentage points in IoU, respectively.
These results suggest that coherent but temporally less distinctive activity provides a useful reference for interpreting local voxel features.

\begin{table}[!t]
\renewcommand{\arraystretch}{1.15}
\caption{Ablation of the link strategy in ELC on EV-UAV~\cite{evuav}. No link removes ELC. SJG selects the event with the strongest propagated support as the donor and excludes the link if the donor lies in the same voxel as the receiver. For the same receivers, Random and Spatiotemporal nearest choose the donor among the past events within the same window ($0<\Delta t\le75$~ms and $\|\Delta\mathbf{x}\|\le9$~px) that belong to a different voxel. Random selects one of them uniformly, and Spatiotemporal nearest selects the event with the largest $k'_{iq}$, that is, the propagation of SJG without the support term $J_q$. All strategies use the same TAC weights and $\gamma_r$.}
\label{tab:link}
\centering
\setlength{\tabcolsep}{4pt}
\begin{tabular}{l|cccc}
\toprule
Link & IoU$\uparrow$ & ACC$\uparrow$ & Pd$\uparrow$ & Fa$\downarrow$ \\
\midrule
No link & 81.72 & 85.31 & 87.17 & \underline{0.28} \\
Random & 85.12 & 88.34 & 89.50 & \textbf{0.26} \\
Spatiotemporal nearest & \underline{86.11} & \underline{90.33} & \underline{90.49} & 0.38 \\
SJG (Ours) & \textbf{87.19} & \textbf{90.93} & \textbf{91.18} & \textbf{0.26} \\
\bottomrule
\end{tabular}
\end{table}

\subsubsection[Evidence-Linked Convolution]{Evidence-Linked Convolution\nocolon}
\paragraph{Effect of the Link Strategy in ELC}
Table~\ref{tab:link} compares ways of choosing the donors of ELC within the same spatiotemporal window.
Even random links improve the IoU by 3.40 percentage points over no link, which suggests that gathering information from nearby past events is helpful even when the donor is not chosen by SJG.
Choosing the spatiotemporally nearest event as the donor further improves the IoU to 86.11\% but increases the Fa to 0.38.
Choosing the donor by the support of SJG gives the highest IoU, ACC, and Pd while keeping the Fa low.

\begin{table}[!t]
\renewcommand{\arraystretch}{1.15}
\caption{Ablation of the ELC components on EV-UAV~\cite{evuav}. Gather denotes the weighting used when gathering the donor features, where TAC is the proposed weighting in Eq.~\eqref{eq:elc_agg}, None removes $A_d$ from both the numerator and the denominator, and Soft scaling removes it only from the denominator, so that a low TAC attenuates the gathered feature. Confidence denotes the link confidence $\gamma_r$, where None fixes $\gamma_r=1$, Learned gate replaces the similarity with a learned gate, and Cosine is the proposed confidence in Eq.~\eqref{eq:elc_gamma}. All settings except the first row, which removes ELC, use the SJG links, and the last row is the full DualRepNet.}
\label{tab:elccomp}
\centering
\setlength{\tabcolsep}{4pt}
\begin{tabular}{l|l|cccc}
\toprule
Gather & Confidence & IoU$\uparrow$ & ACC$\uparrow$ & Pd$\uparrow$ & Fa$\downarrow$ \\
\midrule
\multicolumn{2}{l|}{Without ELC} & 81.72 & 85.31 & 87.17 & 0.28 \\
\midrule
None & None & 85.35 & 88.56 & \underline{90.02} & \textbf{0.24} \\
TAC & None & 85.19 & 88.87 & 88.33 & 0.27 \\
None & Cosine & 85.80 & 88.90 & 88.58 & \textbf{0.24} \\
\midrule
Soft scaling & Cosine & 85.07 & 89.36 & 89.40 & 0.33 \\
TAC & Learned gate & \underline{86.07} & \underline{89.85} & 89.90 & 0.27 \\
\midrule
TAC & Cosine (Ours) & \textbf{87.19} & \textbf{90.93} & \textbf{91.18} & \underline{0.26} \\
\bottomrule
\end{tabular}
\end{table}

\paragraph{Effect of the ELC Components}
Table~\ref{tab:elccomp} evaluates the TAC-gated gather and the link confidence in ELC.
The SJG links alone improve the IoU from 81.72\% to 85.35\%.
Adding only the TAC-gated gather does not improve the IoU further, and adding only the link confidence raises it to 85.80\%.
Using both raises it to 87.19\%, which suggests that the two are complementary: the TAC gate selects reliable donors, and the link confidence determines how much of their information each receiver takes in.
Replacing the TAC gate with soft scaling or the cosine confidence with a learned gate lowers the IoU to 85.07\% and 86.07\%, respectively.

\paragraph{Analysis of Evidence Links}
\label{sec:linkstats}
On the training set, 94.1\% of the evidence links connect voxels outside the $3\times3\times3$ kernel, and 74.7\% lie beyond the range covered by a dilation of 4.
Thus, most evidence links connect voxels that cannot directly exchange information through a single conventional or dilated convolution.
Among the links received by target events, 99.2\% come from target events.
On the test set, 90.8\% of the voxels have a link, a receiver has 1.00 donor voxels on average and at most 2, and 50.8\% of the receivers with a link have a donor with a positive TAC.
Consequently, about 46.1\% of all voxels have a link that passes the TAC gate, and the link confidence then determines how much information each of them receives.

\subsection{Complexity Analysis}
\label{sec:complexity}
The proposed model has 1.2M parameters and requires 19.8~GFLOPs, and network inference takes 59~ms per test sequence with a batch size of 1 on an RTX 3090.
The GFLOPs and inference time are medians over the 24 test sequences (about 7.8~s long on average), and the inference time of each sequence is the median of 10 runs.
Compared with the same backbone without evidence, the proposed modules add 130.8K parameters and 8.0~GFLOPs.
Of these, the evidence-specific transforms $W_A$ and $W_S$ of the Evidence Blocks account for 21.3K parameters and 1.3~GFLOPs, RCR for 98.6K parameters and 6.1~GFLOPs, and ELC for 10.9K parameters and 0.6~GFLOPs.
Separately, TAC, SJG, and donor recording take 55~ms, 21~ms, and 43~ms per sequence, respectively, on a single CPU thread (Intel i9-10900), 119~ms in total.
The total time of evidence computation and network inference is 178~ms, excluding file reading, voxelization, data transfer, and post-processing.
TAC requires up to 2{,}025~ms of future temporal context to compute the reference activity.
Accordingly, the current implementation is designed for offline event-level segmentation, and the reported processing times exclude the acquisition of the input event sequence.

\section{Conclusion}
\label{sec:conclusion}
This work proposed a method for event-based tiny target segmentation that does not rely only on the basis implicitly embedded in learned features but uses explicit evidence obtained from raw events throughout feature learning.
The two complementary types of evidence, temporal distinctiveness and local spatiotemporal coherence, are maintained as a stream separate from the features and serve as conditioning information for refining and integrating features at every stage.
In experiments on EV-UAV, the proposed method achieved higher segmentation performance and a lower false alarm rate than the compared methods with only 1.2M parameters.
In particular, it greatly improved the accuracy of separating the events belonging to targets and reduced the false alarm rate while maintaining a detection rate comparable to that of PACT, the strongest compared method.

\bibliographystyle{IEEEtran}
\bibliography{refs}

\end{document}